\pdfoutput=1
\documentclass[11pt]{article}
\usepackage[T1]{fontenc}
\usepackage[utf8]{inputenc}
\usepackage[a4paper,margin=1in]{geometry}
\usepackage{lmodern}
\usepackage{microtype}
\usepackage{amsmath,amssymb}
\usepackage{graphicx}
\usepackage{booktabs}
\usepackage[table]{xcolor}
\usepackage{caption}
\usepackage{algorithm}
\usepackage{algpseudocode}
\usepackage[round]{natbib}
\usepackage[colorlinks,allcolors=blue!55!black]{hyperref}
\usepackage[capitalise,noabbrev]{cleveref}

\algrenewcommand\algorithmicrequire{\textbf{Input:}}
\algrenewcommand\algorithmicensure{\textbf{Output:}}
\newcommand{\Polar}{\operatorname{Polar}}
\newcommand{\Sinkhorn}{\operatorname{Sinkhorn}_{\varepsilon}}
\newcommand{\Hungarian}{\operatorname{Hungarian}}
\newcommand{\kmeans}{\operatorname{k\text{-}means}}
\DeclareMathOperator*{\argmax}{arg\,max}
\newcommand{\new}[1]{\textcolor{green!40!black}{#1}}

\title{SinkSieve: Finding a Good Start for Unpaired Image-Text Alignment}
\author{Rob van Gastel}
\date{}

\hypersetup{pdftitle={SinkSieve: Finding a Good Start for Unpaired Image-Text Alignment},pdfauthor={Rob van Gastel}}

\begin{document}
\maketitle

\begin{abstract}
Image and text encoders that were trained separately can sometimes be connected by a single rotation, found without any image-text pairs. GeoWarP finds this rotation by matching clusters across the two spaces and then refining the result. On six of the eight image-caption datasets we test, its average Recall@5 is below 5\%. On the four datasets where we test refinement separately, it needs a starting rotation about as good as one fitted on 30 true pairs. The search for that start often fails, for two reasons. The cluster-matching score ranks a wrong matching above the correct one on all eight datasets. Averaging many matchings can also lose a correct one. We propose SinkSieve, which turns every cluster matching into its own candidate rotation. It compares the candidates on held-out single items with successive halving, and refines the best one with soft Sinkhorn matching. With one encoder per side, SinkSieve reaches 25-67\% Recall@5 on seven of the eight datasets, while GeoWarP averages at most 11\%. On the eighth, Flickr30k, both stay near 1\%. With pooled encoders, SinkSieve reaches 60-90\% of the Recall@5 of a rotation fitted on true pairs on all eight. Rotations fitted without pairs also classify CIFAR-10 images with 61\% accuracy, against 47\% for GeoWarP. Applied to image patches, they locate objects with an AUC within 0.04 of ClearCLIP on three benchmarks. Code is available at \url{https://github.com/RobvanGastel/prh-match-without-pairs}.
\end{abstract}

\section{Introduction}

Take an image encoder that has never read a word and a text encoder that has never seen a picture. Give the first a set of photos and the second a set of captions, where no caption belongs to any of the photos. Can a rotation between the two embedding spaces be found?

It may be possible. An encoder places similar items close together. The Platonic Representation Hypothesis \citep{huh2024platonic} states that these layouts become more alike as models improve, because they describe the same world. If photos that are close together have captions that are close together, one rotation can line up the two spaces. Without pairs, that rotation cannot be fitted directly, but the distances \emph{within} each space can still be compared.

GeoWarP \citep{schnaus2026geowarp} uses this idea in two stages. A \emph{search} matches clusters of images to clusters of texts by their similarities within each space, which gives a coarse rotation. \emph{Refinement} then alternates between matching single items and refitting the rotation. On six of the eight datasets we test, its average Recall@5 is below 5\%.

This paper asks why GeoWarP fails on these datasets and which changes improve it. Our contributions are:
\begin{itemize}
  \item We show that refinement succeeds once its starting rotation is about as good as one fitted on 30 true pairs, on the four datasets where we test this (\cref{sec:basin}). The search often does not find such a start. Its score prefers a wrong matching on all eight datasets, and averaging the matchings can lose a correct one (\cref{sec:searchfails}).
  \item We propose SinkSieve, which keeps every matching as a separate start. It selects among the starts with a pair-free score on held-out single items, and refines the best one with soft matching (\cref{sec:method}).
  \item We evaluate SinkSieve on eight image-caption datasets, on zero-shot classification, and on object localisation with patch embeddings (\cref{sec:experiments}). We also report where it fails and how far it stays behind rotations fitted on true pairs.
\end{itemize}

\section{Related work}

\paragraph{Shared structure across modalities.} \citet{huh2024platonic} argue that representations converge across models and modalities. \citet{maniparambil2024vision} find that separately trained vision and language encoders have similar geometry, and use this similarity to match images and captions.

\paragraph{Alignment without parallel data.} Several methods translate words by aligning two embedding spaces without a dictionary. \citet{conneau2018word} learn an initial rotation adversarially and refine it with nearest neighbours. \citet{artetxe2018robust} start from the similarity distributions within each language and refine by self-learning. \citet{alvarezmelis2018gromov} compare the similarities within each space with the Gromov-Wasserstein distance. \citet{grave2019unsupervised} alternate between optimal transport and a Procrustes fit, and call this scheme Wasserstein Procrustes. GeoWarP and our refinement both follow it. For sentence embeddings, \citet{jha2025vec2vec} translate between text encoders without pairs.

\paragraph{Unpaired vision-language matching.} \citet{schnaus2025blind} pose the matching of images and texts as a quadratic assignment problem. GeoWarP \citep{schnaus2026geowarp} applies this to larger sets by matching clusters. ConsensusAlign \citep{yin2026consensus} pools several encoders per modality before fitting one shared rotation, and we adopt its pooling. Three concurrent papers study related questions. \citet{benari2026ucca} study canonical correlation analysis without pairs. \citet{zhao2026rankalign} match classes by the ranks of their similarities. \citet{sun2026matters} analyse when alignment without pairs fails, and find that medical imaging is the hardest case. We compare only with GeoWarP and ConsensusAlign, the two methods closest to ours.

\section{Background}
\label{sec:background}

\paragraph{Problem.} Let the rows of $X \in \mathbb{R}^{n \times d_X}$ be image embeddings and the rows of $Y \in \mathbb{R}^{m \times d_Y}$ text embeddings, centred and scaled to unit length. No row of $X$ is known to belong to any row of $Y$. We look for an orthogonal matrix $W$ and a matching $T$ such that every rotated image is similar to its matched texts:
\begin{equation}
  \max_{W^\top W = I,\; T} \; \langle X W,\, T\, Y \rangle_F .
  \label{eq:wp}
\end{equation}
We call $W$ a rotation, although it may include a reflection. This is the Wasserstein Procrustes problem \citep{grave2019unsupervised}. For a known $T$, the best $W$ has a closed form \citep{schonemann1966generalized}. For a known $W$, the best $T$ is the solution of an optimal transport problem. Both are unknown, so methods start from a rough guess and improve $W$ and $T$ in turns.

\begin{figure}[t]
  \centering
  \includegraphics[width=0.78\linewidth]{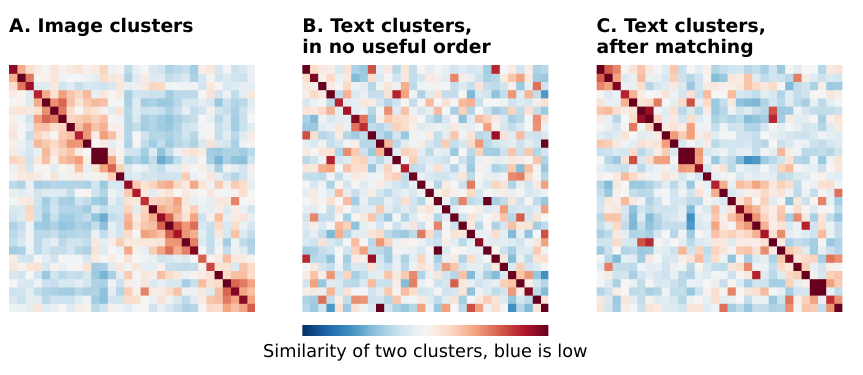}
  \caption{Matching clusters on Flickr30k. Each cell is the similarity of two clusters. \textbf{A} is the image table $K_X$, \textbf{B} the text table $K_Y$ in an arbitrary order, and \textbf{C} the same text table after the search has reordered it, $P K_Y P^\top$.}
  \label{fig:clusters}
\end{figure}

\paragraph{Search.} GeoWarP groups each side into $C = 30$ clusters. The coordinates of the two spaces cannot be compared, but the similarities within each side can. Let the rows of $A$ and $B$ be the mean-centred image and text cluster centres, with similarities $K_X = A A^\top$ and $K_Y = B B^\top$. A permutation matrix $P$ with $P_{ij} = 1$ assigns image cluster $i$ to text cluster $j$. The search maximises
\begin{equation}
  J(P) = \frac{\langle K_X,\, P K_Y P^\top \rangle_F}{\|K_X\|_F\,\|K_Y\|_F}.
  \label{eq:score}
\end{equation}
This score is the linear CKA \citep{kornblith2019similarity} between the matched centres. It equals 1 when the two tables agree up to scale (\cref{fig:clusters}).

\paragraph{Refinement.} Two steps repeat on random batches of single items. \emph{Match}: rotate the images with the current $W$ and match them to texts, which gives $T$. \emph{Rotate}: fit a new rotation to those matches,
\begin{equation}
  X^\top T\, Y = U \Sigma V^\top, \qquad W \gets \Polar\!\left(X^\top T\, Y\right) = U V^\top .
  \label{eq:polar}
\end{equation}
Refinement can work even when many matches are wrong. Correct matches agree on a rotation and add up in $X^\top T\, Y$, while wrong matches partly cancel. Since $W$ is orthogonal, it preserves the distances between images, so it cannot distort them to fit wrong matches.

\Cref{alg:geowarp} summarises GeoWarP. It repeats the cluster matching $S = 30$ times and averages the results into one matrix $M$. Refinement depends on this \emph{single start}.

\begin{algorithm}[t]
\caption{GeoWarP \citep{schnaus2026geowarp}, in a shorter form and without the optional terms for known pairs.}
\label{alg:geowarp}
\small
\begin{minipage}[t]{0.48\linewidth}
\begin{algorithmic}[1]
\Require $X$, $Y$ from one encoder per side, $C = 30$, $S = 30$, $b = 10^4$, $R = 100$
\Ensure rotation $W$
\State $T \gets$ \Call{GeometricInit}{$X, Y, C, S, b$}
\State $W \gets \Polar(X^\top T Y)$
\For{$r = 1, \dots, R$}
  \State $X_B, Y_B \gets$ random batches of $b$ items
  \State $T \gets \Hungarian(X_B W Y_B^\top)$
  \State $W \gets \Polar(X_B^\top T Y_B)$
\EndFor
\State \Return $W$
\end{algorithmic}
\end{minipage}\hfill
\begin{minipage}[t]{0.48\linewidth}
\begin{algorithmic}[1]
\Function{GeometricInit}{$X, Y, C, S, b$}
\For{$s = 1, \dots, S$}
  \State $X_B, Y_B \gets$ random batches of $b$ items
  \State $A_s \gets \kmeans(X_B, C)$
  \State $B_s \gets \kmeans(Y_B, C)$
  \State $P_s \gets \argmax_{P} J(P)$
\EndFor
\State $M \gets \frac{1}{SC} \sum_{s} A_s^\top P_s B_s$
\State \Return $\Hungarian(X M Y^\top)$ in blocks of $b$
\EndFunction
\end{algorithmic}
\end{minipage}
\end{algorithm}

\section{Why unpaired matching fails}
\label{sec:diagnosis}

\subsection{Refinement needs a good start}
\label{sec:basin}

We first test refinement separately from the search. True pairs are used here only to build starts and to measure results. The images and texts used for refinement never belong together, and refinement uses the soft matching of \cref{sec:refine}.

\begin{figure}[t]
  \centering
  \includegraphics[width=\linewidth]{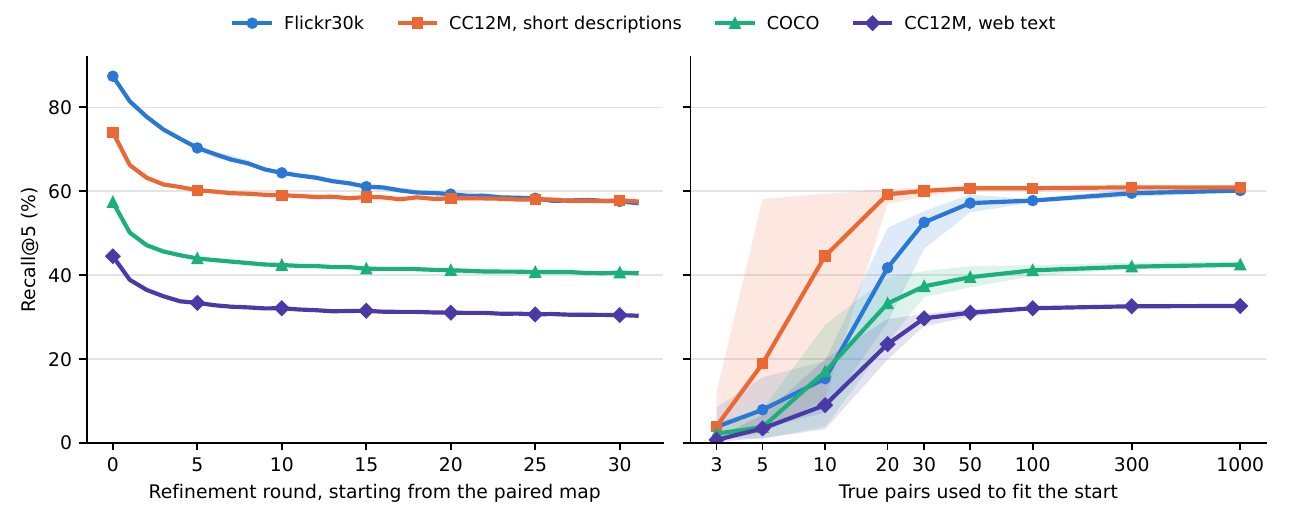}
  \caption{Refinement in isolation, with one encoder per side. \textbf{Left:} Recall@5 per round when starting from a rotation fitted on all true pairs. \textbf{Right:} Recall@5 after refinement, against the number of true pairs behind the start. Lines are means over four seeds and bands span the lowest to the highest seed.}
  \label{fig:refinement}
\end{figure}

\paragraph{The best possible start.} \Cref{fig:refinement} (left) starts from a rotation fitted on all true pairs. Refinement moves away from it. On Flickr30k, Recall@5 falls from 87\% to 57\% over 31 rounds, with most of the loss in the first ten. No photo has its own caption in the data, so refinement matches it to captions of similar photos. The rotation that fits those captions best differs from the one fitted on true pairs. The curves flatten after the first rounds. Even from the best start, refinement ends below the rotation fitted on pairs.

\paragraph{Worse starts.} \Cref{fig:refinement} (right) fits the start on only a few true pairs. With 5 pairs, refinement on Flickr30k ends at 8\%. With 30 pairs it ends at 53\%, close to the 60\% reached from 1{,}000 pairs. The other three datasets show the same steep rise. The search therefore needs a start about as good as one fitted on 30 pairs, not an accurate rotation.

\subsection{The search often returns a bad start}
\label{sec:searchfails}

The search fails for two reasons. First, its score prefers a wrong matching to the correct one. Using true pairs, we determine the correct matching of the clusters and compare its score $J$ with that of the matching the search selects (\cref{app:clusterscore}). The selected, wrong matching scores higher on all eight datasets. On Flickr30k the scores are 0.823 for the selected matching and 0.746 for the correct one. A stronger solver for \cref{eq:score} would not help, because the correct matching does not have the highest score. Second, averaging can lose a correct matching. Averaging the matchings into $M$ is meant to cancel their mistakes, which fails when most of them are wrong. On CC12M with short descriptions, the average of 128 matchings has a Recall@5 of at most 0.3\%, while the best single matching among the same 128 reaches 49-53\%. On this dataset, good starts are among the candidates. The remaining problem is to recognise them without pairs.

\section{SinkSieve}
\label{sec:method}

SinkSieve (\cref{alg:sinksieve}) changes both parts of the search. Every cluster matching becomes its own start, and the starts are compared on single images and texts instead of clusters. The name combines \emph{Sinkhorn}, the matching used in refinement, with \emph{sieve}, for the successive halving that removes bad starts. It has four steps.
\begin{enumerate}
  \item \textbf{Split.} A random quarter of the images and of the texts, $X_v$ and $Y_v$, is set aside to compare rotations. The search uses the rest, $X_t$ and $Y_t$. Neither part contains a photo together with its own caption.
  \item \textbf{GeometricInit*.} Clusters are matched as in GeoWarP, but $S = 512$ times and without the average. Each matching yields a rotation $W_s = \Polar(A_s^\top P_s B_s)$.
  \item \textbf{SuccessiveHalving.} The 512 rotations are refined in stages, and the worse half is dropped after each stage. The best of the last 16 is kept.
  \item \textbf{Refine.} The selected rotation is refined on all items, in six passes.
\end{enumerate}

\begin{algorithm}[t]
\caption{SinkSieve. Green lines are added to or changed from GeoWarP. Further settings are in \cref{app:implementation}.}
\label{alg:sinksieve}
\small
\begin{minipage}[t]{0.47\linewidth}
\begin{algorithmic}[1]
\Require $X$, $Y$ from one encoder per side or several pooled, $C = 30$, $S = 512$, $b = 10^4$, $R = 32$
\Ensure rotation $W$
\State \new{$X_t, X_v, Y_t, Y_v \gets$ \Call{Split}{$X, Y$}}
\State \new{$\{W_s\} \gets$ \Call{GeometricInit*}{$X_t, Y_t, C, S, b$}}
\State \new{$W \gets$ \Call{SuccessiveHalving}{$\{W_s\}, R$}}
\For{\new{$i = 1, \dots, 6$}}
  \State \new{$W \gets$ \Call{Refine}{$X, Y, W, R$}}
\EndFor
\State \Return $W$
\Statex
\Function{Refine}{$X, Y, W, K$}
  \For{$r = 1, \dots, K$}
    \State $X_B, Y_B \gets$ random batches of $b$ items
    \State \new{$T \gets \Sinkhorn(X_B W Y_B^\top)$}
    \State $W \gets \Polar(X_B^\top T Y_B)$
  \EndFor
  \State \Return $W$
\EndFunction
\end{algorithmic}
\end{minipage}\hfill
\begin{minipage}[t]{0.5\linewidth}
\begin{algorithmic}[1]
\Function{GeometricInit*}{$X, Y, C, S, b$}
\For{$s = 1, \dots, S$}
  \State $X_B, Y_B \gets$ random batches of $b$ items
  \State $A_s \gets \kmeans(X_B, C)$
  \State $B_s \gets \kmeans(Y_B, C)$
  \State $P_s \gets \argmax_{P} J(P)$
  \State \new{$W_s \gets \Polar(A_s^\top P_s B_s)$}
\EndFor
\State \Return \new{$\{W_s\}_{s=1}^S$}
\EndFunction
\Statex
\Function{SuccessiveHalving}{$\{W_s\}, R$}
\State \new{$\mathcal{I} \gets \{1, \dots, S\}$}
\For{\new{$K = 2, 4, 8, 16, 32$}}
  \State \new{$W_s \gets$ \Call{Refine}{$X_t, Y_t, W_s, K$} for $s \in \mathcal{I}$}
  \State \new{$z_s \gets$ score of $W_s$ on $X_v, Y_v$ (\cref{eq:z})}
  \State \new{$\mathcal{I} \gets$ the half of $\mathcal{I}$ with the highest $z_s$}
\EndFor
\State \new{$W_s \gets$ \Call{Refine}{$X_t, Y_t, W_s, R$} for $s \in \mathcal{I}$}
\State \new{$z_s \gets$ score of $W_s$ on $X_v, Y_v$ for $s \in \mathcal{I}$}
\State \new{\Return the $W_s$ with the highest $z_s$}
\EndFunction
\end{algorithmic}
\end{minipage}
\end{algorithm}

\subsection{Selecting a start without pairs}
\label{sec:halving}

Refining all 512 starts fully would be slow, and many of them are bad. Following successive halving \citep{jamieson2016nonstochastic}, every start first receives $K = 2$ rounds of refinement. The better half continues with 4 rounds, the better half of those with 8, and so on. Each of the five stages costs about the same, because half as many rotations receive twice as many rounds. The 16 remaining rotations receive a full refinement of $R = 32$ rounds.

\begin{figure}[t]
  \centering
  \includegraphics[width=0.5\linewidth]{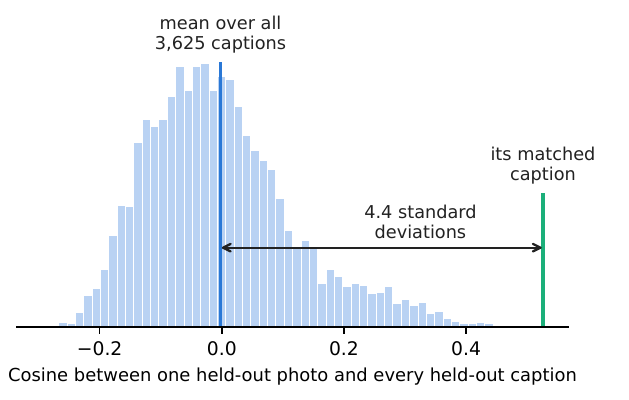}
  \caption{The score of one held-out Flickr30k photo. Its matched caption lies 4.4 standard deviations above the mean over all 3{,}625 held-out captions.}
  \label{fig:score}
\end{figure}

Dropping the worse half requires a score that uses no pairs. We measure how far the matched texts of a held-out image stand out from all other texts:
\begin{equation}
  G = X_v W_s Y_v^\top, \qquad T = \Sinkhorn(G), \qquad
  z_s = \frac{1}{n_v} \sum_{i=1}^{n_v} \frac{\sum_j T_{ij}\, G_{ij} - \mu_i}{\sigma_i} .
  \label{eq:z}
\end{equation}
Here $G_{ij}$ is the similarity between held-out image $i$ and held-out text $j$. The values $\mu_i$ and $\sigma_i$ are the mean and standard deviation of row $i$ of $G$, and each row of $T$ sums to one. The score is the average number of standard deviations by which matched texts lie above the mean (\cref{fig:score}).

\subsection{Sinkhorn refinement}
\label{sec:refine}

GeoWarP refines with Hungarian matching, which gives every image exactly one text. We use entropic optimal transport \citep{cuturi2013sinkhorn} instead, so an image can spread its weight over several texts. Soft matching suits the unpaired setting, in which no image has an exact counterpart. Smaller values of $\varepsilon$ give a sharper matching, and every pass lowers $\varepsilon$ from 0.012 to 0.0042. The uniform marginals give every image and every text the same total weight, so a few captions cannot be matched to most of the images.

\subsection{Pooled encoders and the CCA readout}

$X$ and $Y$ can come from one encoder per side or from several pooled encoders. We pool as in ConsensusAlign \citep{yin2026consensus}. The centred embeddings of all encoders of one modality are concatenated and reduced with PCA to 768 dimensions. Each encoder also gets a rotation into the pooled space, fitted on the same items within one modality. With these rotations, a rotation fitted in the pool can be used with a single encoder per side at test time.

For retrieval, the final rotation can be replaced by canonical correlation analysis \citep[CCA;][]{hotelling1936relations}, computed on the final matching. CCA gives more weight to the directions that both sides share. Unlike a rotation, it does not preserve distances.

\section{Experiments}
\label{sec:experiments}

\subsection{Setup}

\paragraph{Datasets.} We use eight image-caption datasets. COCO \citep{lin2014coco} and Flickr30k \citep{young2014flickr} have captions written by people. CC12M \citep{changpinyo2021cc12m} has web photos, which we use with three types of text: the original web text, and short and long descriptions generated by LLaVA-NeXT \citep{liu2024llavanext}. Open Images is used with transcribed spoken descriptions from Localized Narratives \citep{ponttuset2020localized}. TextCaps \citep{sidorov2020textcaps} has captions that mention text visible in the photo. VizWiz \citep{gurari2020vizwiz} has photos taken by people who are blind, captioned by others.

\paragraph{Unpaired split.} The training pairs are divided at random into two halves. We take images from one and texts from the other, at most 41{,}000 of each, and drop texts whose caption also belongs to a selected image. When an image has several captions, their embeddings are averaged. The test set has 5{,}000 held-out pairs, except for TextCaps (3{,}166) and Flickr30k (1{,}000). A smaller test set is easier, so results should be compared within a dataset and not across datasets.

\paragraph{Encoders.} For images we pool DINOv2-B and DINOv2-G \citep{oquab2024dinov2} with DINOv3-L and DINOv3-H+ \citep{simeoni2025dinov3}. For texts we pool MPNet \citep{song2020mpnet}, Qwen3-Embedding-8B \citep{zhang2025qwen3embedding} and Platonic-JEPA \citep{balestriero2026platonic}. For COCO we use the embeddings published by \citet{schnaus2026geowarp}, with seven sets for images and three for texts. In the setting with one encoder per side, we use DINOv3-L and MPNet, or DINOv2-G and MPNet on COCO. All methods, pooled or not, are \emph{tested} with this same pair of encoders.

\paragraph{Baselines and references.} GeoWarP and ConsensusAlign run with the authors' code and default settings on the same splits. As a supervised reference, we fit a rotation and a CCA on the true pairs of the training images.

\paragraph{Metrics.} Recall@5 is the percentage of queries with the true match among the five nearest items, averaged over image-to-text and text-to-image retrieval. Guessing gives 0.1-0.5\%. We also report FOSCTTM \citep{liu2019jointly}, the fraction of samples closer than the true match, where 0 is perfect and 0.5 is chance. Retrieval results are averaged over four seeds.

\subsection{Retrieval without pairs}

\begin{figure}[t]
  \centering
  \includegraphics[width=0.92\linewidth]{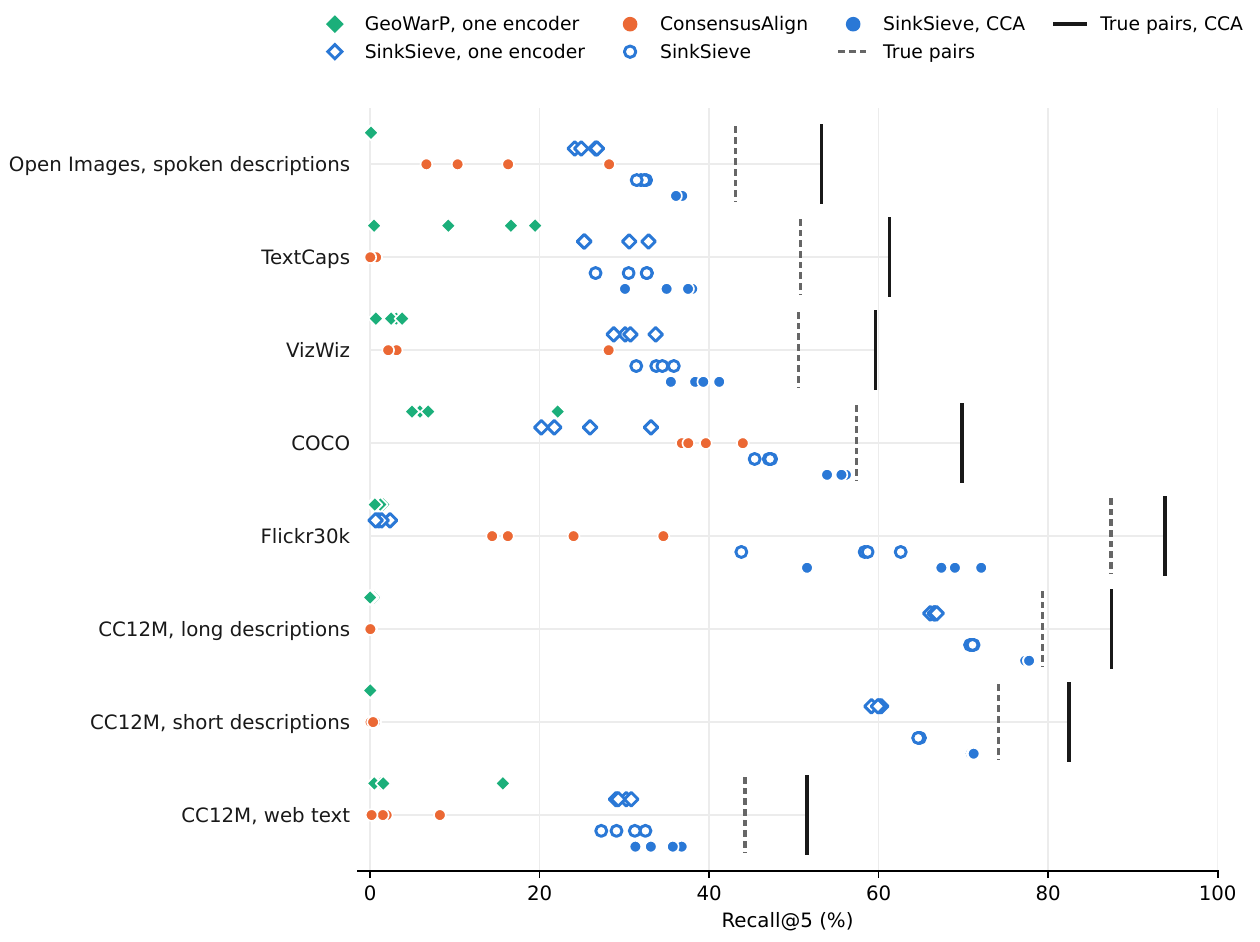}
  \caption{Recall@5 without pairs on eight datasets. Each marker is one of four seeds. Diamonds use one encoder per side for the fit and circles use pooled encoders. Vertical lines are fitted on true pairs. Every result uses a rotation unless marked CCA. \Cref{tab:recall} lists the numbers.}
  \label{fig:results}
\end{figure}

\Cref{fig:results,tab:recall} show the results, and \cref{tab:foscttm} shows the FOSCTTM of the same runs.

\paragraph{One encoder per side.} GeoWarP averages about 10\% on COCO and TextCaps, and less than 5\% on the other six datasets. SinkSieve reaches 25-67\% on seven of the eight. On Flickr30k both fail, at about 1\%. There, none of the 512 starts was good enough to refine, so successive halving had nothing to select.

\paragraph{Pooled encoders.} With pooled encoders, SinkSieve goes from 1\% to 56\% on Flickr30k, and from 25\% to 47\% on COCO. On the other datasets pooling adds at most 7 points. ConsensusAlign uses the same pooled encoders. It reaches 40\% on COCO but 3\% or less on TextCaps and on all three versions of CC12M. On every dataset, the worst seed of SinkSieve is better than the best seed of ConsensusAlign.

\paragraph{Compared with true pairs.} The rotation found by SinkSieve reaches 60-90\% of the Recall@5 of a rotation fitted on true pairs. The CCA readout adds 4-9 points, which brings SinkSieve to 34-78\%. CCA fitted on true pairs is still 10-29 points better.

\paragraph{Search or refinement?} \Cref{fig:refinement} (right) gives an estimate of what refinement can reach from a good start with one encoder per side. From a start fitted on 1{,}000 pairs, it reaches 61\% on CC12M with short descriptions, 33\% on CC12M with web text, 43\% on COCO and 60\% on Flickr30k. SinkSieve with one encoder reaches 60\%, 30\%, 25\% and 1\%. On CC12M it is within 3 points of the estimate. On COCO it is 17 points below, and on Flickr30k 59 points. On these two datasets, the search limits the result.

\begin{table}[t]
  \centering
  \caption{Recall@5 in percent, mean $\pm$ standard deviation over four seeds. For true pairs, only the mean is shown. GeoWarP and ``SinkSieve, one enc.''\ fit on one encoder per side, ConsensusAlign and the other SinkSieve columns on pooled encoders. Bold marks the best result without pairs.}
  \label{tab:recall}
  \footnotesize
  \setlength{\tabcolsep}{3.5pt}
  \resizebox{\linewidth}{!}{%
  \begin{tabular}{lccccc@{\hskip 12pt}cc}
    \toprule
    & \multicolumn{5}{c}{Without pairs} & \multicolumn{2}{c}{True pairs} \\
    \cmidrule(r{8pt}){2-6} \cmidrule{7-8}
    Dataset & GeoWarP & SinkSieve, one enc. & ConsensusAlign & SinkSieve & SinkSieve, CCA & Rotation & CCA \\
    \midrule
Open Images & $0.1${\scriptsize$\,\pm\,0.1$} & $25.6${\scriptsize$\,\pm\,1.3$} & $15.4${\scriptsize$\,\pm\,9.4$} & $32.1${\scriptsize$\,\pm\,0.5$} & $\mathbf{36.5}${\scriptsize$\,\pm\,0.3$} & $43.1$ & $53.3$ \\
TextCaps & $11.4${\scriptsize$\,\pm\,8.5$} & $28.5${\scriptsize$\,\pm\,3.8$} & $0.4${\scriptsize$\,\pm\,0.3$} & $30.6${\scriptsize$\,\pm\,2.9$} & $\mathbf{35.1}${\scriptsize$\,\pm\,3.6$} & $50.8$ & $61.3$ \\
VizWiz & $2.5${\scriptsize$\,\pm\,1.3$} & $30.8${\scriptsize$\,\pm\,2.1$} & $8.9${\scriptsize$\,\pm\,12.8$} & $33.9${\scriptsize$\,\pm\,1.9$} & $\mathbf{38.6}${\scriptsize$\,\pm\,2.4$} & $50.5$ & $59.6$ \\
COCO & $9.9${\scriptsize$\,\pm\,8.2$} & $25.3${\scriptsize$\,\pm\,5.8$} & $39.5${\scriptsize$\,\pm\,3.2$} & $46.7${\scriptsize$\,\pm\,0.9$} & $\mathbf{55.3}${\scriptsize$\,\pm\,1.0$} & $57.4$ & $69.8$ \\
Flickr30k & $0.9${\scriptsize$\,\pm\,0.5$} & $1.3${\scriptsize$\,\pm\,0.7$} & $22.3${\scriptsize$\,\pm\,9.2$} & $55.9${\scriptsize$\,\pm\,8.3$} & $\mathbf{65.0}${\scriptsize$\,\pm\,9.2$} & $87.4$ & $93.8$ \\
CC12M, long & $0.2${\scriptsize$\,\pm\,0.2$} & $66.5${\scriptsize$\,\pm\,0.3$} & $0.1${\scriptsize$\,\pm\,0.0$} & $71.0${\scriptsize$\,\pm\,0.2$} & $\mathbf{77.5}${\scriptsize$\,\pm\,0.2$} & $79.3$ & $87.5$ \\
CC12M, short & $0.0${\scriptsize$\,\pm\,0.0$} & $59.9${\scriptsize$\,\pm\,0.5$} & $0.2${\scriptsize$\,\pm\,0.3$} & $64.8${\scriptsize$\,\pm\,0.1$} & $\mathbf{71.0}${\scriptsize$\,\pm\,0.2$} & $74.1$ & $82.5$ \\
CC12M, web text & $4.7${\scriptsize$\,\pm\,7.3$} & $29.8${\scriptsize$\,\pm\,0.8$} & $3.0${\scriptsize$\,\pm\,3.6$} & $30.0${\scriptsize$\,\pm\,2.3$} & $\mathbf{34.2}${\scriptsize$\,\pm\,2.5$} & $44.2$ & $51.6$ \\
    \bottomrule
  \end{tabular}}
\end{table}

\paragraph{Using pairs from another dataset.} Pairs from another dataset can work better than no pairs. On Flickr30k, a rotation fitted on pairs from CC12M reaches 76\%, against 56\% for SinkSieve fitted on Flickr30k without pairs.

\paragraph{Which captions are chosen?} \Cref{fig:captions} shows the captions picked for eight Flickr30k test photos, taken at equal steps through the test set. Four of the eight photos get their own caption. Most of the other four captions describe a related scene, such as a different wedding or another lone person on a mountain.

\subsection{Classification without labels}

The rotation can classify images without labelled examples. Following \citet{schnaus2026geowarp}, we fit on COCO without pairs and test on 50{,}000 images each from CIFAR-10 and CIFAR-100 \citep{krizhevsky2009cifar}. For each class we embed 18 sentences, such as ``a photo of a cat'', and average the embeddings. Each image gets the class with the most similar embedding. We use the seven image encoders of \citet{schnaus2026geowarp}, which are versions of DINOv2, DINOv3, Franca \citep{venkataramanan2025franca} and iBOT \citep{zhou2022ibot}, and their three text encoders, MPNet, Qwen3-Embedding-8B and Qwen3-8B \citep{yang2025qwen3}. Every one of the 21 encoder pairs gets its own fit, without pooling, over five seeds. The GeoWarP numbers are those published by \citet{schnaus2026geowarp}.

\begin{figure}[t]
  \centering
  \includegraphics[width=0.8\linewidth]{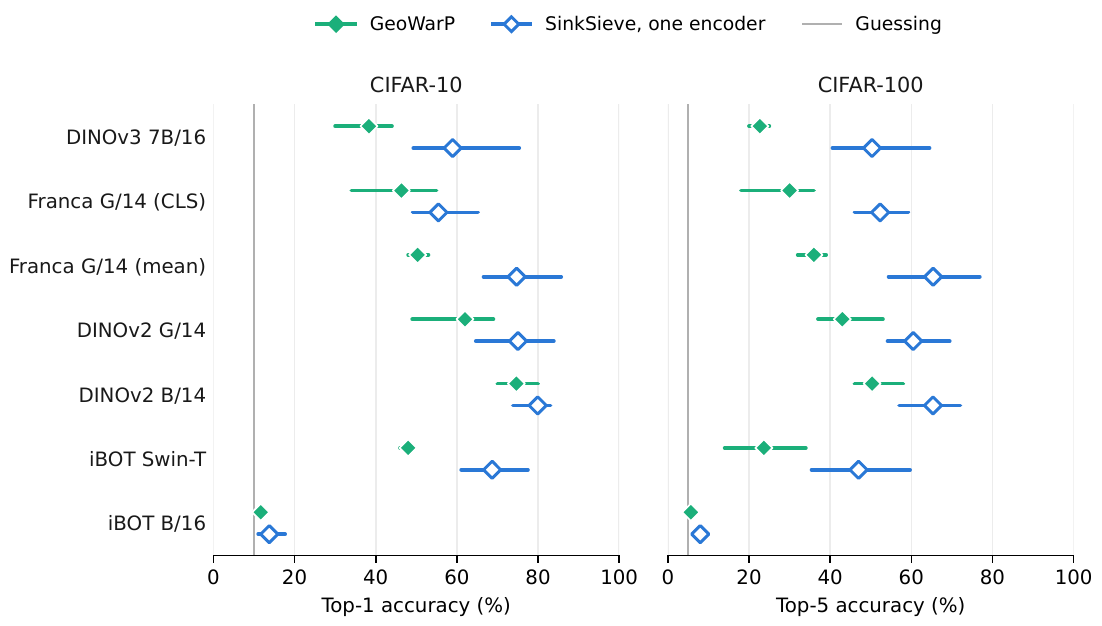}
  \caption{Zero-shot accuracy with rotations fitted on COCO without pairs, for one image and one text encoder. Diamonds are averages over three text encoders, and lines run from the lowest to the highest. The GeoWarP numbers are from \citet{schnaus2026geowarp}.}
  \label{fig:cifar}
\end{figure}

SinkSieve is better on average for all seven image encoders (\cref{fig:cifar}). Over all 21 pairs it reaches 61\% top-1 on CIFAR-10 and 50\% top-5 on CIFAR-100, against 47\% and 30\% for GeoWarP. For individual pairs, GeoWarP is ahead in 4 of the 42 comparisons (\cref{tab:cifar}). With iBOT B/16, both methods stay close to chance.

\subsection{Localising objects with the same rotation}

SinkSieve is fitted on whole images, with one embedding per image. DINOv3 also gives an embedding for every patch of $16 \times 16$ pixels. We apply the rotation to these patches without any further fitting, and compare each patch with a sentence such as ``a photo of a car''.

\begin{figure}[t]
  \centering
  \includegraphics[width=\linewidth]{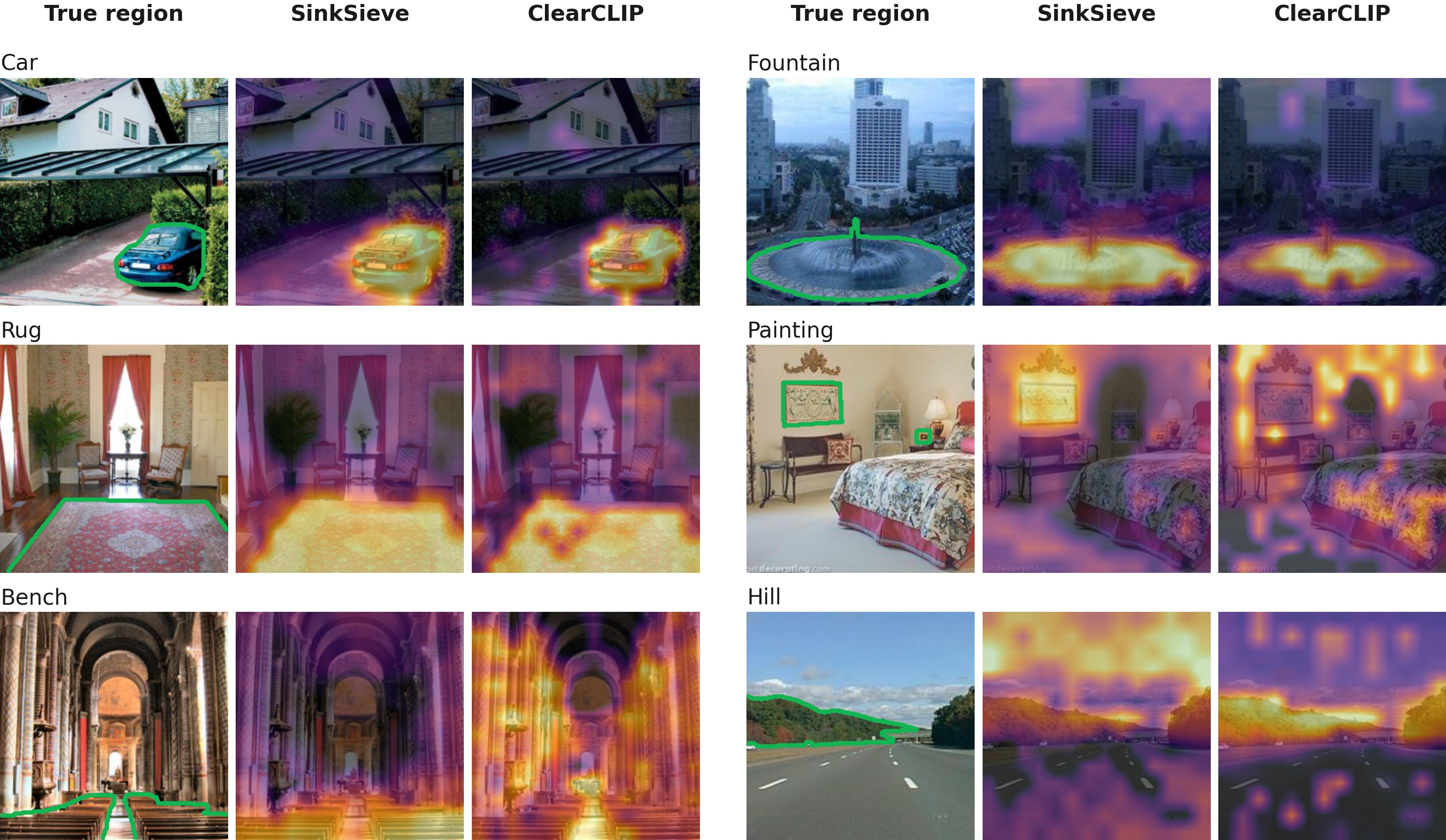}
  \caption{Heatmaps of SinkSieve and ClearCLIP on ADE20K. The examples were chosen by hand: three that both methods find (car, fountain, rug), two that only SinkSieve finds (painting, bench), and one that only ClearCLIP finds (hill).}
  \label{fig:heatmaps}
\end{figure}

We compare with ClearCLIP \citep{lan2024clearclip}, which derives heatmaps from a CLIP model \citep{radford2021clip} trained on 400 million image-text pairs. We use 1{,}000 images each from ADE20K \citep{zhou2017ade20k}, RefCOCO \citep{yu2016refcoco} and VOC 2012 \citep{everingham2010voc}. The metric is the AUC of the heatmap, the probability that a pixel inside the object scores higher than a pixel outside it.

\begin{table}[t]
  \centering
  \caption{Localisation AUC over 1{,}000 images per benchmark. SinkSieve is averaged over four seeds. Bold marks the better of SinkSieve and ClearCLIP. The last column is a reference, a rotation fitted on the true pairs of CC12M.}
  \label{tab:localisation}
  \small
  \begin{tabular}{lccc}
    \toprule
    Benchmark & SinkSieve, no pairs & ClearCLIP & Rotation, true pairs \\
    \midrule
    ADE20K & $\mathbf{0.896}$ & $0.870$ & $0.907$ \\
    RefCOCO & $\mathbf{0.796}$ & $0.779$ & $0.795$ \\
    VOC 2012 & $0.854$ & $\mathbf{0.894}$ & $0.884$ \\
    \bottomrule
  \end{tabular}
\end{table}

SinkSieve scores higher on ADE20K and RefCOCO, and ClearCLIP scores higher on VOC 2012 (\cref{tab:localisation,fig:heatmaps}). The two methods use different backbones. ClearCLIP uses a ViT-B/16, and SinkSieve uses the larger DINOv3-L. On all three benchmarks, SinkSieve is at most 0.03 below the rotation fitted on true pairs, although it was fitted without pairs and only on whole images.

\section{Limitations}

\paragraph{Unequal search budgets and no full ablation.} SinkSieve uses 512 cluster matchings, while the baselines run with their default of 30. We did not run the baselines with an equal budget, nor measure separately how much the number of starts, the held-out selection and the Sinkhorn matching each contribute. The failure analysis in \cref{sec:searchfails} suggests that more matchings alone would not help when they are averaged, but it does not replace such an ablation.

\paragraph{Text encoders have seen some captions.} The MPNet model was trained on captions of COCO and Flickr30k, though not on the photos.

\paragraph{No guarantee of success.} With one encoder per side the method fails on Flickr30k, and we do not provide a rule for detecting such a failure without pairs. Results also depend slightly on the GPU, because small rounding differences can change the matching. All datasets contain natural photos. \citet{sun2026matters} report that alignment without pairs fails in domains such as medical imaging.

\section{Conclusion}

On all eight datasets we tested, a rotation fitted on true pairs reaches a Recall@5 of 43-87\%. Without pairs, the difficulty is finding a start that is good enough to refine. The cluster score ranks a wrong matching above the correct one, and averaging the matchings can lose a correct one. SinkSieve keeps the matchings apart and compares them on held-out single items. With pooled encoders, it reaches an average Recall@5 of 30-71\%, while GeoWarP, which uses one encoder per side, averages at most 11\%. Rotations fitted on true pairs are still better on every dataset. With one encoder per side, the search limits the result on COCO and Flickr30k. On CC12M with short descriptions and with web text, refinement is the limit, because it ends below the rotation fitted on pairs even from a good start.


\bibliographystyle{plainnat}
\bibliography{refs}

\clearpage
\appendix

\section{Implementation details}
\label{app:implementation}

\Cref{tab:settings} lists the settings, which are the same for all datasets.

\begin{table}[h]
  \centering
  \caption{Settings of SinkSieve.}
  \label{tab:settings}
  \small
  \begin{tabular}{llc}
    \toprule
    Step & Setting & Value \\
    \midrule
    Pooling & PCA dimensions & 768 \\
    Split & Held-out share & 0.25 \\
    GeometricInit* & Clusters $C$ & 30 \\
     & Matchings $S$ & 512 \\
     & Items per k-means run $b$ & 10{,}000 \\
     & Random starts per assignment problem & 512 \\
    SuccessiveHalving & Rounds per stage & 2, 4, 8, 16, 32 \\
     & Rotations in the final stage & 16 \\
     & Items per batch, all stages but the final & 5{,}000 \\
     & $\varepsilon$ of the score & 0.006 \\
    Refine & Rounds $R$ & 32 \\
     & Items per batch $b$ & 10{,}000 \\
     & $\varepsilon$, first to last round & 0.012 to 0.0042 \\
     & Matchings averaged for the returned rotation & last 20 \\
     & Final passes & 6 \\
    \bottomrule
  \end{tabular}
\end{table}

\paragraph{Embeddings.} Images are resized to $224 \times 224$ pixels and embedded as the mean over the class, register and patch tokens. Texts are cut off at 256 tokens. For COCO, we use the published embeddings of \citet{schnaus2026geowarp} instead.

\paragraph{Search space.} The search and all stages of successive halving except the final one use only the leading principal directions of each side. The number of directions is 32, 64, 128 or 256. We choose the value closest, on a logarithmic scale, to the geometric mean of the effective ranks of $X$ and $Y$. If that mean is below 16, we use 16 instead. The effective rank is the exponential of the entropy of the normalised PCA spectrum. The score in these stages uses at most 5{,}000 held-out items per side.

\paragraph{Cluster matching.} Clusters come from k-means with greedy k-means++ seeding \citep{arthur2007kmeans}. The assignment problem in \cref{eq:score} is solved from 512 random starts. Each start runs Frank-Wolfe on the relaxed problem \citep{vogelstein2015fast}, is rounded to a permutation, and is improved with pairwise swaps and random perturbations.

\paragraph{Averaging in Refine.} The rotation returned by one pass is fitted to the sum of the cross-covariances $X_B^\top T\, Y_B$ of its last 20 rounds. Items are matched on their leading principal directions. The number of directions is at most 768, and at most one twelfth of the number of training items.

\paragraph{CCA readout.} Let $\hat{C}$ be the cross-covariance of the final matching, averaged over five batches. Let $S_X$ and $S_Y$ be the inverse square roots of the within-modality covariances, regularised with a ridge equal to the mean variance. We compute the singular value decomposition $S_X \hat{C} S_Y = U \Lambda V^\top$ and clip $\Lambda$ to $[0, 1]$. Images are then mapped by $S_X U \Lambda^{1/2}$ and texts by $S_Y V \Lambda^{1/2}$.

\paragraph{Localisation.} For ADE20K and VOC 2012, the short side of an image is resized to 256 pixels and the central $224 \times 224$ pixels are used. One class is drawn at random among those that cover 3-55\% (ADE20K) or 2-60\% (VOC) of the crop. Heatmaps are upsampled bilinearly to the size of the mask. SinkSieve and the paired reference are fitted on CC12M.

\section{Comparing cluster scores}
\label{app:clusterscore}

The comparison in \cref{sec:searchfails} uses 32 clusterings per dataset. The \emph{selected} matching is the output of the solver. For the \emph{correct} matching, we fit a rotation on true pairs, rotate the image centres with it, and assign them to text centres with the Hungarian algorithm. This matching then gets the same local search with pairwise swaps. Without this step, the correct matching could score lower only because it had not been locally improved. We report the median of $J$ over the clusterings.

\section{Additional results}

\begin{table}[h]
  \centering
  \caption{FOSCTTM for the runs of \cref{tab:recall}, lower is better. Mean $\pm$ standard deviation over four seeds. A perfect matching has 0 and guessing gives 0.5. Bold marks the best result without pairs.}
  \label{tab:foscttm}
  \footnotesize
  \setlength{\tabcolsep}{3.5pt}
  \resizebox{\linewidth}{!}{%
  \begin{tabular}{lccccc@{\hskip 12pt}cc}
    \toprule
    & \multicolumn{5}{c}{Without pairs} & \multicolumn{2}{c}{True pairs} \\
    \cmidrule(r{8pt}){2-6} \cmidrule{7-8}
    Dataset & GeoWarP & SinkSieve, one enc. & ConsensusAlign & SinkSieve & SinkSieve, CCA & Rotation & CCA \\
    \midrule
Open Images & $0.583${\scriptsize$\,\pm\,0.012$} & $0.022${\scriptsize$\,\pm\,0.002$} & $0.090${\scriptsize$\,\pm\,0.063$} & $0.016${\scriptsize$\,\pm\,0.000$} & $\mathbf{0.013}${\scriptsize$\,\pm\,0.000$} & $0.010$ & $0.006$ \\
TextCaps & $0.159${\scriptsize$\,\pm\,0.243$} & $0.016${\scriptsize$\,\pm\,0.004$} & $0.416${\scriptsize$\,\pm\,0.109$} & $\mathbf{0.015}${\scriptsize$\,\pm\,0.005$} & $0.016${\scriptsize$\,\pm\,0.009$} & $0.006$ & $0.004$ \\
VizWiz & $0.240${\scriptsize$\,\pm\,0.068$} & $0.018${\scriptsize$\,\pm\,0.003$} & $0.186${\scriptsize$\,\pm\,0.111$} & $0.016${\scriptsize$\,\pm\,0.002$} & $\mathbf{0.015}${\scriptsize$\,\pm\,0.004$} & $0.009$ & $0.006$ \\
COCO & $0.108${\scriptsize$\,\pm\,0.055$} & $0.016${\scriptsize$\,\pm\,0.006$} & $0.010${\scriptsize$\,\pm\,0.005$} & $0.004${\scriptsize$\,\pm\,0.000$} & $\mathbf{0.003}${\scriptsize$\,\pm\,0.000$} & $0.002$ & $0.001$ \\
Flickr30k & $0.443${\scriptsize$\,\pm\,0.031$} & $0.437${\scriptsize$\,\pm\,0.061$} & $0.139${\scriptsize$\,\pm\,0.045$} & $0.025${\scriptsize$\,\pm\,0.008$} & $\mathbf{0.017}${\scriptsize$\,\pm\,0.008$} & $0.003$ & $0.001$ \\
CC12M, long & $0.550${\scriptsize$\,\pm\,0.069$} & $0.003${\scriptsize$\,\pm\,0.000$} & $0.539${\scriptsize$\,\pm\,0.034$} & $0.002${\scriptsize$\,\pm\,0.000$} & $\mathbf{0.001}${\scriptsize$\,\pm\,0.000$} & $0.002$ & $0.001$ \\
CC12M, short & $0.589${\scriptsize$\,\pm\,0.011$} & $0.006${\scriptsize$\,\pm\,0.000$} & $0.534${\scriptsize$\,\pm\,0.047$} & $0.004${\scriptsize$\,\pm\,0.000$} & $\mathbf{0.002}${\scriptsize$\,\pm\,0.000$} & $0.002$ & $0.001$ \\
CC12M, web text & $0.342${\scriptsize$\,\pm\,0.180$} & $0.035${\scriptsize$\,\pm\,0.003$} & $0.279${\scriptsize$\,\pm\,0.190$} & $0.037${\scriptsize$\,\pm\,0.006$} & $\mathbf{0.030}${\scriptsize$\,\pm\,0.006$} & $0.015$ & $0.010$ \\
    \bottomrule
  \end{tabular}}
\end{table}

\begin{table}[h]
  \centering
  \caption{Zero-shot accuracy in percent for every pair of an image and a text encoder. SinkSieve shows the mean $\pm$ standard deviation over five seeds. The GeoWarP numbers are the means published by \citet{schnaus2026geowarp}. Guessing gives 10\% on CIFAR-10 and 5\% on CIFAR-100. Bold marks the better method.}
  \label{tab:cifar}
  \footnotesize
  \begin{tabular}{lcccccc}
    \toprule
    & \multicolumn{2}{c}{MPNet} & \multicolumn{2}{c}{Qwen3-Embedding-8B} & \multicolumn{2}{c}{Qwen3-8B} \\
    \cmidrule(lr){2-3} \cmidrule(lr){4-5} \cmidrule(lr){6-7}
    Image encoder & GeoWarP & SinkSieve & GeoWarP & SinkSieve & GeoWarP & SinkSieve \\
    \midrule
\multicolumn{7}{l}{\textit{CIFAR-10, top-1}} \\
DINOv3 7B/16 & $44$ & $\mathbf{49.3}${\scriptsize$\,\pm\,7.7$} & $41$ & $\mathbf{52.2}${\scriptsize$\,\pm\,17.4$} & $30$ & $\mathbf{75.4}${\scriptsize$\,\pm\,9.5$} \\
Franca G/14 (CLS) & $\mathbf{55}$ & $49.1${\scriptsize$\,\pm\,9.7$} & $50$ & $\mathbf{65.2}${\scriptsize$\,\pm\,7.6$} & $34$ & $\mathbf{52.1}${\scriptsize$\,\pm\,9.6$} \\
Franca G/14 (mean) & $48$ & $\mathbf{66.6}${\scriptsize$\,\pm\,9.3$} & $50$ & $\mathbf{71.9}${\scriptsize$\,\pm\,4.5$} & $53$ & $\mathbf{85.7}${\scriptsize$\,\pm\,1.9$} \\
DINOv2 G/14 & $\mathbf{69}$ & $64.7${\scriptsize$\,\pm\,3.1$} & $49$ & $\mathbf{76.6}${\scriptsize$\,\pm\,5.3$} & $68$ & $\mathbf{83.9}${\scriptsize$\,\pm\,0.8$} \\
DINOv2 B/14 & $70$ & $\mathbf{73.8}${\scriptsize$\,\pm\,6.8$} & $74$ & $\mathbf{82.9}${\scriptsize$\,\pm\,3.6$} & $80$ & $\mathbf{83.1}${\scriptsize$\,\pm\,9.5$} \\
iBOT Swin-T & $46$ & $\mathbf{61.1}${\scriptsize$\,\pm\,13.7$} & $49$ & $\mathbf{67.5}${\scriptsize$\,\pm\,13.5$} & $49$ & $\mathbf{77.5}${\scriptsize$\,\pm\,0.9$} \\
iBOT B/16 & $10$ & $\mathbf{12.6}${\scriptsize$\,\pm\,5.6$} & $\mathbf{13}$ & $11.0${\scriptsize$\,\pm\,4.0$} & $12$ & $\mathbf{17.7}${\scriptsize$\,\pm\,9.2$} \\
\midrule\multicolumn{7}{l}{\textit{CIFAR-100, top-5}} \\
DINOv3 7B/16 & $25$ & $\mathbf{40.6}${\scriptsize$\,\pm\,8.8$} & $23$ & $\mathbf{45.9}${\scriptsize$\,\pm\,10.4$} & $20$ & $\mathbf{64.5}${\scriptsize$\,\pm\,4.6$} \\
Franca G/14 (CLS) & $36$ & $\mathbf{46.0}${\scriptsize$\,\pm\,3.2$} & $36$ & $\mathbf{51.7}${\scriptsize$\,\pm\,5.3$} & $18$ & $\mathbf{59.3}${\scriptsize$\,\pm\,9.5$} \\
Franca G/14 (mean) & $32$ & $\mathbf{54.4}${\scriptsize$\,\pm\,6.0$} & $39$ & $\mathbf{64.8}${\scriptsize$\,\pm\,2.8$} & $37$ & $\mathbf{76.9}${\scriptsize$\,\pm\,0.6$} \\
DINOv2 G/14 & $39$ & $\mathbf{54.1}${\scriptsize$\,\pm\,6.8$} & $37$ & $\mathbf{57.8}${\scriptsize$\,\pm\,4.4$} & $53$ & $\mathbf{69.5}${\scriptsize$\,\pm\,0.6$} \\
DINOv2 B/14 & $46$ & $\mathbf{57.0}${\scriptsize$\,\pm\,3.5$} & $47$ & $\mathbf{67.0}${\scriptsize$\,\pm\,3.0$} & $58$ & $\mathbf{72.1}${\scriptsize$\,\pm\,2.4$} \\
iBOT Swin-T & $14$ & $\mathbf{35.4}${\scriptsize$\,\pm\,2.8$} & $23$ & $\mathbf{45.9}${\scriptsize$\,\pm\,3.5$} & $34$ & $\mathbf{59.7}${\scriptsize$\,\pm\,0.9$} \\
iBOT B/16 & $5$ & $\mathbf{7.7}${\scriptsize$\,\pm\,3.9$} & $\mathbf{7}$ & $6.6${\scriptsize$\,\pm\,3.8$} & $5$ & $\mathbf{9.6}${\scriptsize$\,\pm\,3.0$} \\
    \bottomrule
  \end{tabular}
\end{table}

\newcommand{\photo}[4]{\begin{minipage}[t]{0.235\linewidth}\centering
  #1\\[3pt]
  \raggedright\scriptsize\textbf{#2}\\#3\\\textit{#4}\end{minipage}}

\begin{figure}[p]
  \centering
  \photo{\includegraphics[width=\linewidth,height=2.7cm,keepaspectratio]{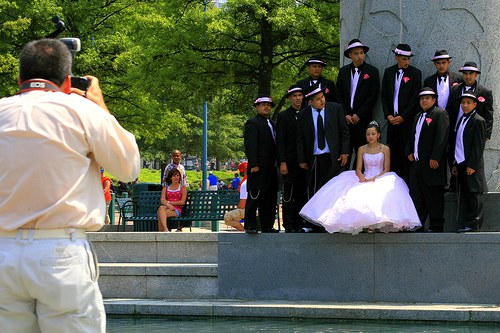}}{True caption at rank 2}{An Asian bride, wearing a white wedding dress, is holding a bouquet of flowers while her bridesmaids are standing in the background.}{True: A bride in a light pink dress poses for a picture with male relatives and is being photographed by a man in a cream shirt with white pants.}\hfill
  \photo{\includegraphics[width=\linewidth,height=2.7cm,keepaspectratio]{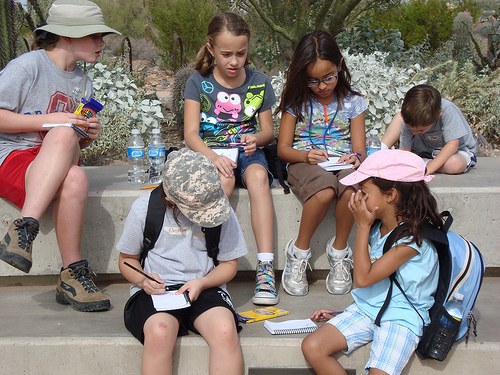}}{True caption at rank 4}{A man and a woman holding two young boys are sitting on a park bench, posing for a photograph.}{True: These children are gathered together writing notes related to a field trip.}\hfill
  \photo{\includegraphics[width=\linewidth,height=2.7cm,keepaspectratio]{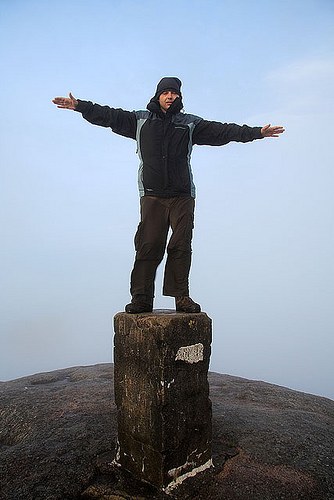}}{True caption at rank 7}{A lone person jumping through the air from one snowy mountain to another.}{True: The man is standing on a stone stump on top of a hill with his arms outstretched.}\hfill
  \photo{\includegraphics[width=\linewidth,height=2.7cm,keepaspectratio]{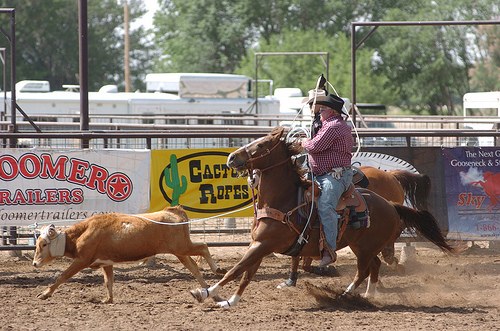}}{Its own caption}{Two men who are riding on two horses both are trying to rope a bull in a rodeo.}{}

  \vspace{12pt}
  \photo{\includegraphics[width=\linewidth,height=2.7cm,keepaspectratio]{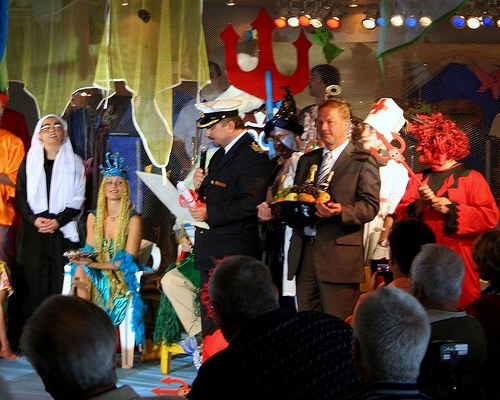}}{Its own caption}{A group of costumed adults, including a devil and a sorcerer, look on as a man dressed as a sea captain speaks into a microphone while standing next to a man in a brown suit who is holding a large fruit basket.}{}\hfill
  \photo{\includegraphics[width=\linewidth,height=2.7cm,keepaspectratio]{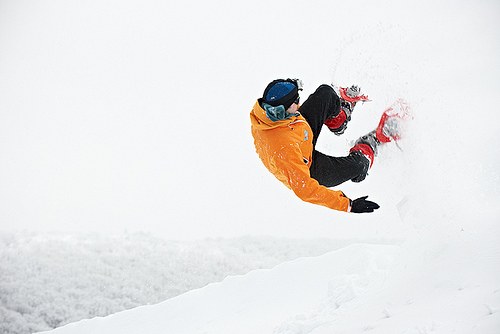}}{Its own caption}{A snowboarder is catching air on a snowy hill while wearing protective snow gear.}{}\hfill
  \photo{\includegraphics[width=\linewidth,height=2.7cm,keepaspectratio]{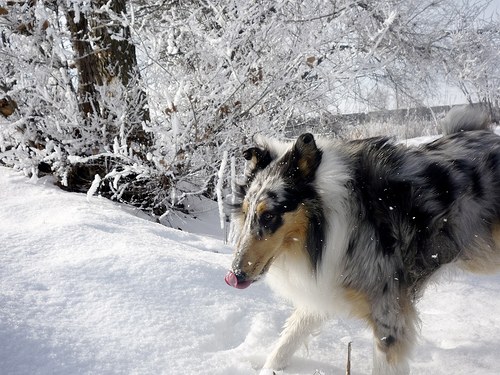}}{Its own caption}{A black, white and brown dog waking in the snow with a red toy in its mouth near an icey tree.}{}\hfill
  \photo{\includegraphics[width=\linewidth,height=2.7cm,keepaspectratio]{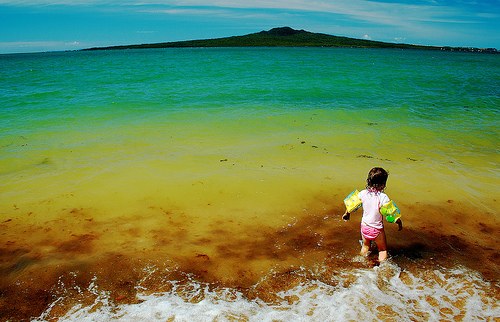}}{True caption at rank 2}{A small child in water with a splash encircling him while the white clouds float over the mountains.}{True: A young girl wades out into the water wearing safety floatation devices on her arms.}
  \caption{Captions picked by SinkSieve for eight Flickr30k photos out of all 1{,}000 test captions, without using any pairs. The photos were taken at equal steps through the test set. In this run the true caption is in the top 5 for 69\% of the test photos, against 94\% for CCA fitted on true pairs. Captions are shown as they appear in the dataset.}
  \label{fig:captions}
\end{figure}

\end{document}